\documentclass[conference]{IEEEtran}
\usepackage{times}

\usepackage[numbers]{natbib}
\usepackage{graphicx}
\usepackage{amsmath,amssymb}
\usepackage{booktabs}
\usepackage{tabularx}
\usepackage{xcolor}
\usepackage[bookmarks=true]{hyperref}

\hypersetup{
  pdftitle={Hold with a Plate, Act with Two Digits: An Asymmetric Hand for Supported Dexterity},
  pdfauthor={Yirui Yuan, Chenxu Zhang, Wolin Liang, Zhanpeng Jin, Yang Gao},
  pdfsubject={Robotics},
  pdfkeywords={dexterous hands, actuator allocation, hand design},
  hidelinks
}

\newcommand{\handname}{HASP}                       
\newcommand{\T}{\mathcal{T}}
\newcommand{\Tsd}{\mathcal{T}_{\mathrm{SD}}}
\newcolumntype{Y}{>{\raggedright\arraybackslash}X}

\begin{document}

\title{Hold with a Plate, Act with Two Digits:\\An Asymmetric Hand for Supported Dexterity}

\author{
  \IEEEauthorblockN{Yirui Yuan\textsuperscript{*}, Chenxu Zhang\textsuperscript{*},
    Wolin Liang, Zhanpeng Jin, and Yang Gao}
  \IEEEauthorblockA{South China University of Technology\\
    {\small\textsuperscript{*}Equal contribution and shared first authorship.}}
}

\maketitle
\pagestyle{plain}
\thispagestyle{plain}

\begin{abstract}
Robot hand design has long been framed as a question of how many degrees of freedom a hand needs. We ask instead where the actuators should go. We identify \emph{supported dexterity}: tasks in which one part of the hand holds an object steady while another part acts on it. Current hands are poorly matched to this regime. Across 59 audited hands (of 184 surveyed), five-finger designs with 6 to 22 actuators assign 50--60\% of them to the middle, ring, and little fingers; yet across six human hand datasets these are the fingers whose motion is most compressible ($R^2\approx0.85$ under a single shared command), whereas thumb and index motion is nearly independent. We hypothesize that, at a fixed actuator budget, concentrating independent actuation in the thumb and index finger and replacing these three fingers with an actively posed wide support preserves supported dexterity. We instantiate this hypothesis in \handname{} (Hold-and-Act with a Support Plate), an 11-actuator hand with a 4+4+3 allocation whose geometry is searched for thumb--index dexterity and support-based holding, report first simulation results (7 of 10 teleoperated hold-and-pull trials, against 3 and 1 for two baselines), and specify tests that could falsify it, including a predicted failure boundary at tools that require an independent middle finger.
\end{abstract}

\section{Introduction}
\label{sec:intro}

Since Napier distinguished power grips from precision grips~\cite{napier1956}, robot hand design has revolved around one question: how many degrees of freedom does a hand need? Grippers and underactuated hands grasp and carry objects with one to a few actuators~\cite{dollar2010,catalano2014}; anthropomorphic hands spend 16--22 actuators on in-hand dexterity~\cite{wujihand,sharpawave}; mid-budget designs such as the 13-actuator MIDAS Hand~\cite{midas} and task-driven morphology optimization~\cite{handcdo,houseofdextra} fill the space in between. Where the actuators should go has rarely been studied on its own: the allocation either follows the anthropomorphic, finger-by-finger layout or is set implicitly by a single-task objective. We study this question and argue that, at a fixed actuator budget, allocation substantially changes which tasks a hand can perform.

\begin{figure}[t]
  \centering
  \includegraphics[width=0.93\columnwidth]{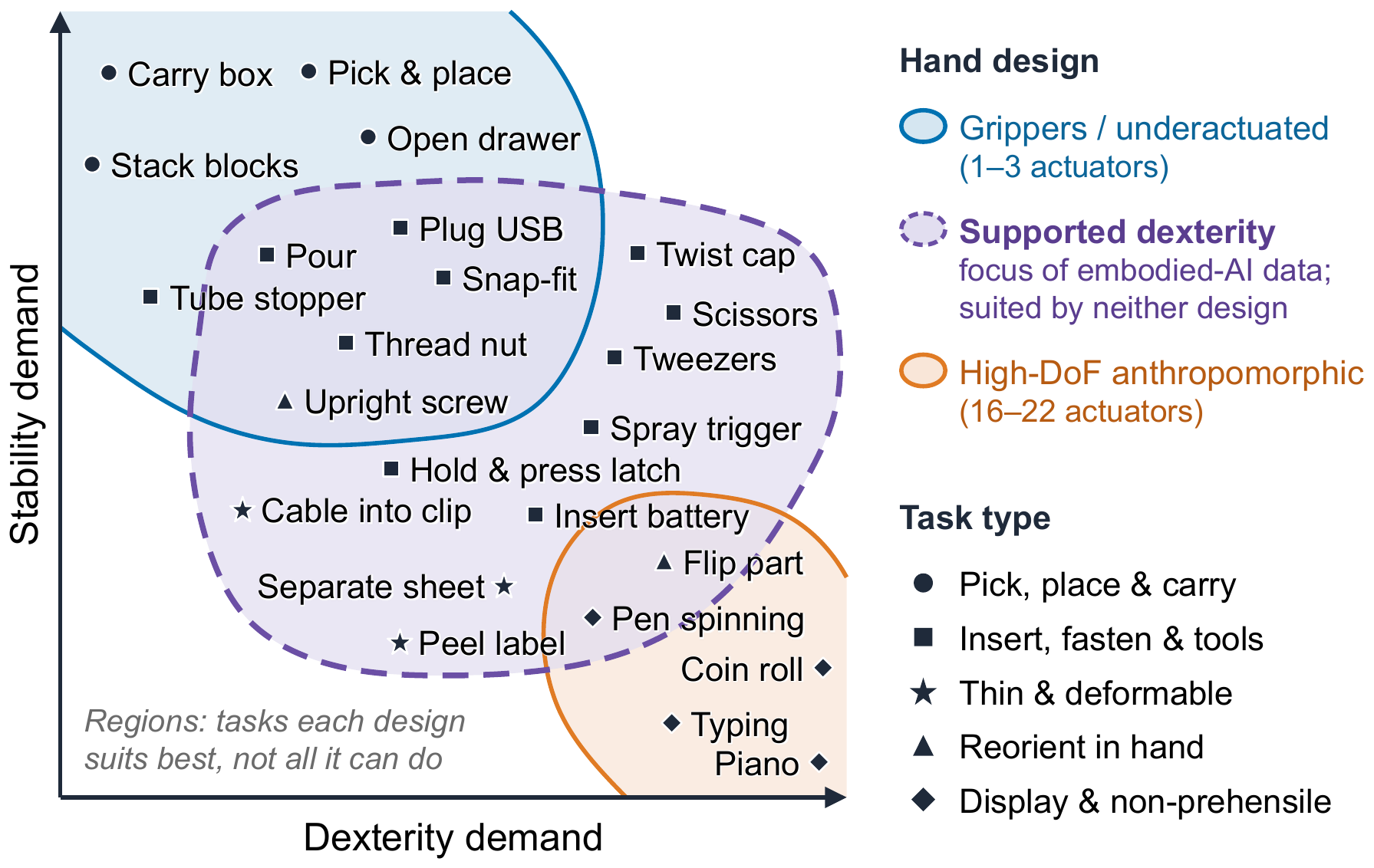}
  \caption{Representative embodied tasks placed by dexterity and stability demand; markers give the task type. Supported dexterity (dashed) lies between grippers and high-DoF anthropomorphic hands.}
  \label{fig:taskmap}
\end{figure}

Allocation matters because tasks do not load the hand uniformly. Placed on a plane of dexterity demand versus stability demand (Fig.~\ref{fig:taskmap}), representative embodied tasks lie roughly along a diagonal. In between lies a large body of tool use and fine manipulation, such as cutting with scissors, pulling a spray trigger, or twisting a cap with one hand. These tasks require one part of the hand to hold the object while another part acts on it, a coexistence of fixing and manipulating long noted in manipulation taxonomies~\cite{elliott1984,bullock2013}. We call this regime \emph{supported dexterity}.

Supported dexterity is a regime that embodied-AI data collection targets heavily, yet it falls between the two existing design routes. Grippers and underactuated hands cover only its low-dexterity part; anthropomorphic hands cover it at the cost of redundant actuators and harder learning. Among the 59 hands we audited (of 184 surveyed), five-finger designs assign 50--60\% of their actuators to the middle, ring, and little fingers (hereafter the ulnar fingers; we denote their share by $\rho$) whether they have 6 actuators or 22, while support still relies on narrow fingers. The human hand divides labor the other way: in six public datasets, thumb and index motion can hardly be predicted from the other fingers, whereas the flexion of the ulnar fingers is well fit by a single shared command ($R^2\approx0.85$), and together with the palm they supply 41--57\% of the stable contact area. Existing hands thus place most of their actuators on the most compressible part of the human hand.

Our principle is therefore to replicate the functional division of the human hand rather than its anatomy: degrees of freedom go where independent motion is needed, and contact surface goes where support is needed. We present \handname{} (Hold-and-Act with a Support Plate; Fig.~\ref{fig:main}), an asymmetric hand with a 4+4+3 allocation. The thumb and index finger (4 actuators each) remain independent; the ulnar fingers and part of the palm are merged into an active wide support, the support plate of the name, with 3 actuators, so that one actively posed surface replaces three supporting fingers. Its allocation and geometry are set by a task-guided search that scores thumb--index dexterity and holding by the support and palm in equal parts. Because the thumb and index finger keep their kinematic correspondence with the human hand, human motion can still drive it directly.

We give a preliminary validation in simulation: under a common protocol, we compare \handname{} with three 11-actuator baselines and a 20-actuator five-finger hand on automatic grasping, and we test a supported-dexterity task, holding a spray bottle while pulling its trigger, under data-glove teleoperation. In grasping, \handname{} is the best 11-actuator design on fine pickup and beats its narrow-finger counterpart on every holding measure, while five-finger hands stay ahead on large objects. Under teleoperation, \handname{} completes 7 of 10 hold-and-pull trials, against 3 of 10 for its narrow-finger counterpart and 1 of 10 for the 20-actuator hand. Functional ablations, offline mapping of human demonstrations, and hardware experiments are open directions (Sec.~\ref{sec:plan}).

\textbf{Contributions.} (i) The actuator-allocation problem, the supported-dexterity regime, and an allocation principle derived from 184 dexterous hands and six human hand datasets. (ii) \handname{}, a 4+4+3 asymmetric hand whose allocation and geometry are selected by a two-round search over 8--12 actuators. (iii) A same-budget comparison in simulation and the experiments that would refute each hypothesis.

\section{Related Work}
\label{sec:related}

\textbf{Actuator budget.} Existing dexterous hands control actuation cost along three routes. The first buys dexterity with actuator count, as in the 20-DoF Wuji Hand~\cite{wujihand} and the 22-DoF Sharpa Wave~\cite{sharpawave}. The second buys simplicity with sharing: underactuated and synergy-based hands drive many joints with few actuators, at the cost of independent contact adjustment~\cite{catalano2014,dollar2010}. The third reshapes morphology at a medium budget, including the four-finger, 13-actuator MIDAS Hand~\cite{midas}, the three-finger TwinDEX~\cite{twindex}, and co-design methods that search palm--finger layouts for grasp stability~\cite{handcdo} or in-hand rotation~\cite{houseofdextra}. These works answer how many actuators a hand needs and what it should look like, but not which fingers should receive them. Closest to ours is the Berkeley QUAD Hand~\cite{quadhand}: 8 actuators drive four fingers, with independent radial fingers and compliantly coupled ulnar fingers. QUAD still obtains support from coupled narrow fingers; we replace the ulnar fingers and part of the palm with an active 3-actuator wide support and derive the allocation from task demands and human hand data.

\textbf{Human hand function and human data.} Finger independence is not uniform across digits~\cite{hagerross2000,lang2004}, grasp postures are dominated by a few synergies~\cite{santello1998}, and stable multi-finger prehension relies on coordinated force sharing~\cite{zatsiorsky2008}; manipulation taxonomies separate hand actions that fix an object from those that manipulate it~\cite{elliott1984,bullock2013}. Robotics has imitated the form of these regularities, as in hands built on postural synergies~\cite{catalano2014}, or used them as a reference for evaluation~\cite{shilati2026,pomdar}; we instead turn ``which fingers move and which fingers hold'' into quantitative evidence for allocation. This division also bears on human data: retargeting methods typically assume a robot hand roughly isomorphic to the human hand~\cite{handa2020,qin2022}, whereas \handname{} keeps kinematic correspondence only at the thumb and index finger and expresses the remaining information in the object frame (Sec.~\ref{sec:obs-demo}).

\section{Observations: Dexterity Rarely Comes Without Support}
\label{sec:obs}

\subsection{Tasks: Dexterity Mostly Occurs Under Support}
\label{sec:obs-task}

To avoid selecting tasks in favor of a candidate design, we fix the target task space $\T$ before design. Drawing on grasp and manipulation taxonomies~\cite{feix2016,elliott1984,bullock2013} and robot dexterity benchmarks~\cite{pomdar,shilati2026}, we divide prehensile tasks into three stages (stable holding, fine manipulation, and in-hand manipulation) and list tasks whose stability is provided by the environment, such as typing, separately as non-prehensile. Each representative task is rated low, medium, or high ($\mathrm{L}<\mathrm{M}<\mathrm{H}$) on six functional demands and then projected onto two axes (Fig.~\ref{fig:taskmap}): the dexterity demand $m(\tau)$ is the highest rating among independent motion, contact reconfiguration, and in-hand motion, and the stability demand $s(\tau)$ is the rating of stable holding. Supported dexterity is the set of tasks in which neither demand is below medium:
\begin{equation}
\Tsd = \{\, \tau \in \T \mid s(\tau) \ge \mathrm{M},\; m(\tau) \ge \mathrm{M} \,\}.
\end{equation}

\textbf{Finding 1: prehensile tasks that need dexterity mostly need support as well.} In Fig.~\ref{fig:taskmap}, 15 of the 24 representative tasks fall inside $\Tsd$ and two more lie on its border with high-DoF hands; the high-dexterity, low-stability corner contains only non-prehensile or display tasks such as typing and coin rolling. $\Tsd$ is therefore the main target of our design and evaluation.

\subsection{Existing Hands: Half the Actuators Go to the Most Compressible Part}
\label{sec:obs-hands}

We compiled 184 dexterous-hand entries from academia and industry, covering 83 institutions and companies, and checked the actuator allocation of 59 mechanical models axis by axis (wrist degrees of freedom excluded). Recall that $\rho$ is the share of active actuators assigned to the ulnar fingers.

\textbf{Finding 2: existing hands give about half of their actuators to the ulnar fingers, yet support still comes from narrow fingers.} From the 6-actuator BrainCo Revo~2~\cite{brainco} to the 22-DoF Sharpa Wave~\cite{sharpawave}, $\rho$ stays within 50--60\% for five-finger hands; the only clear exception is the Berkeley QUAD Hand~\cite{quadhand}, which lowers $\rho$ to 25\% through compliant coupling. The task benefit of the ulnar actuators has rarely been tested in a controlled way: among public evaluations, only POMDAR~\cite{pomdar} compares joint-locked configurations of one hand under a unified protocol.

\subsection{Human Hands: Motion in the Thumb and Index Finger, Stability from an Adjustable Surface}
\label{sec:obs-human}

Judging the allocation of existing hands requires a reference. We select the clips that fall in $\T$ from six public human hand datasets (ContactPose~\cite{brahmbhatt2020}, GigaHands~\cite{gigahands}, EgoDex~\cite{egodex}, OakInk2~\cite{oakink2}, ARCTIC~\cite{arctic}, and HOT3D~\cite{hot3d}) and compute statistics stratified by the three stages.

\textbf{Finding 3: in the human hand, motion concentrates in the thumb and index finger, and stability is provided by a surface formed by the palm and the ulnar fingers; this surface can be realized with fewer actuators, but it must be actively posable.} Thumb and index motions are essentially independent (the correlation of their flexion velocities is close to zero) and can hardly be predicted from the other fingers. In contrast, the flexion of the ulnar fingers is fit by a single shared command ($R^2\approx0.85$), and together with the palm they supply 41--57\% of the stable contact area across the three stages. Compression has three boundaries. With a single channel, 18--24\% of active windows have an error above $10^\circ$, which drops to 6--7\% with a second channel. Keeping independent middle-finger flexion raises the retained hinge torque of scissors from 79.8\% to 92.9\%, while it hardly matters for tweezers. Replacing the ulnar fingers with two posable support surfaces covers 95--97\% of their original contacts, whereas a single rigid plane covers only 55--61\%. We therefore expect tools that require independent middle-finger force, such as scissors, to mark the capability boundary once the ulnar fingers are merged.

\subsection{Implications for Human Demonstrations and Testable Hypotheses}
\label{sec:obs-demo}

Is human data still usable once the robot hand no longer mirrors the human hand finger by finger? Of the three ways such data is used (teleoperation, policy training, and demonstration-guided reinforcement learning), mainly teleoperation depends on per-finger correspondence, and mainly at the thumb and index finger; object states, task phases, and contacts can be expressed in the object frame.

The three findings give one design guideline: concentrate independent actuation in the thumb and index finger, and hand the function of the ulnar fingers to a structure with fewer actuators that actively adjusts its pose, opposes the palm, and keeps more than one actuation channel. This yields three hypotheses, of which Sec.~\ref{sec:exp} tests H2. \textbf{H1}: the demand for independent control concentrates in the thumb and index finger, and stable holding and enveloping can be taken over by the wide support and the palm at a limited and well-delimited loss. \textbf{H2}: at the same actuator budget, this asymmetric allocation outperforms even-allocation and narrow-finger designs on $\Tsd$ and approaches higher-budget anthropomorphic hands on $\T$. \textbf{H3}: the asymmetric design can still execute human demonstrations and benefit from them in policy learning.

\section{Design: An Observation-Guided Asymmetric Hand}
\label{sec:design}

\begin{figure*}[t]
  \centering
  \includegraphics[width=\textwidth]{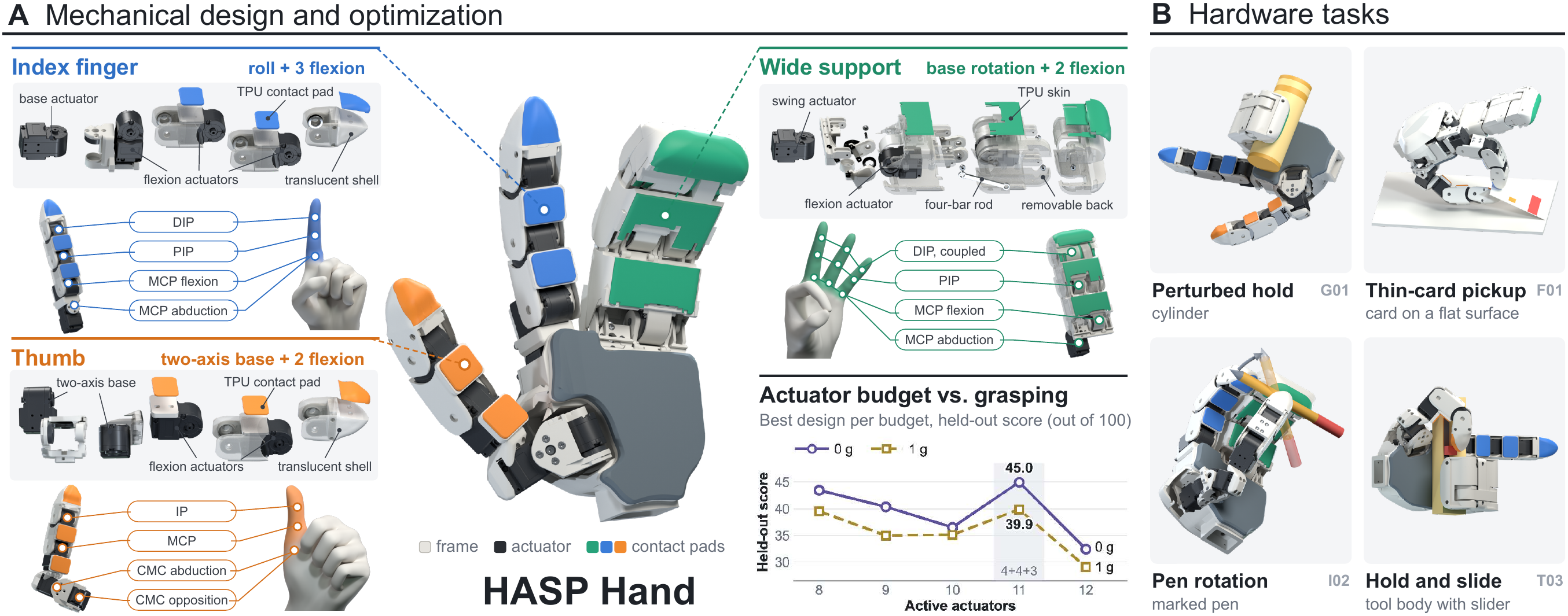}
  \caption{\handname{}. (a) The 11-actuator hand (4 thumb, 4 index, and 3 wide-support actuators) with, for each module, an exploded view and its joint correspondence to the human hand. The plot shows the held-out score of the best design at each actuator budget, without gravity (0\,g) and under normal gravity (1\,g). (b) Rendered setups of the four tasks planned for the hardware prototype.}
  \label{fig:main}
\end{figure*}

Fig.~\ref{fig:main} summarizes the design.

\subsection{Functional Architecture}
\label{sec:design-arch}

\handname{} consists of three modules (Fig.~\ref{fig:main}a). The independently actuated thumb and index finger (4 actuators each) form the manipulation unit for opposition, pinching, and contact relocation. The wide support (3 actuators) replaces the ulnar fingers and, together with the palm, forms the support unit: an opposing support region that holds the object steady while leaving room for the thumb and index finger to act. Its base side swing adjusts the lateral position and orientation of the contact surface, its proximal flexion controls opening and the enveloping range, and its distal flexion, with a coupled tip segment, adjusts the contact pose at the tip. The hand has 11 actuators in total, with $\rho=27\%$.

\subsection{Task-Guided Morphology Optimization}
\label{sec:design-opt}

With the architecture fixed, the actuator allocation and the geometry are chosen by a two-round whole-hand search, with a grasp optimization inside each candidate. We enumerate 17 allocations with 8--12 actuators. Each fixes the actuation and coupling of the modules; the search varies link dimensions, actuator placement, base poses, the palm, and contact surfaces. The thumb design draws on the MIDAS Hand~\cite{midas}, and the 4- and 3-actuator index fingers on the HX5 hand~\cite{hx5} and MIDAS, though the resulting modules differ from both; the wide support is our own design. The first round draws 256 Sobol samples~\cite{sobol1967} per allocation; hands that assemble without interference are screened by a fast geometric estimate of thumb--index pinch poses and of enclosure by the support and palm. The second round perturbs the best first-round hands in a narrowed range and ranks proposals by the density ratio between the top quarter of the screen and the rest.  Of about 6,000 proposals, 214 hands receive the full evaluation.

\begin{table}[t]
  \caption{Terms of the design score: thumb--index kinematics (top) and holding (bottom).}
  \label{tab:opt}
  \centering
  \footnotesize
  \setlength{\tabcolsep}{3pt}
  \begin{tabularx}{\columnwidth}{@{}p{2.6cm}Y@{}}
    \toprule
    Term & Measured as \\
    \midrule
    Human motion correspondence & Thumb and index tip positions and contact directions against human data \\
    Thumb opposition & Interference-free reach of three targets on the index finger \\
    Pinch coverage & Pinch poses that meet pad-facing, travel, and clearance conditions \\
    Relative-motion manipulability & Singular-value ratio of the relative thumb--index Jacobian at reached pinches \\
    \midrule
    Support--palm hold & Trials in which the support and palm alone hold the object \\
    Support--palm perturbation & Resistance to forces and torques in 12 directions after the hold \\
    Thumb--index pinch hold & Trials in which the two pads alone hold the object \\
    \bottomrule
  \end{tabularx}
\end{table}

The full evaluation finds two grasps for every object: a hold by the wide support and palm alone, and a pinch by the thumb and index pads alone. Object pose and joint angles are sampled and refined by bounded least squares until the designated surfaces meet the object, and the hand is closed in MuJoCo to check contact, holding, and interference. The grasp that best resists perturbation is selected without gravity and tested twice: without gravity (0\,g), which measures how well the contacts enclose the object regardless of its weight, and under gravity (1\,g), which adds the load the hand must carry. Each hand is scored out of 100 (Table~\ref{tab:opt}), half for thumb--index kinematics and half for holding; acting while holding is not scored here and is tested in Sec.~\ref{sec:exp}. Within each budget, the hand is selected by the mean of its 0\,g and 1\,g scores on 12 development objects and reported on 14 held-out objects.

Fig.~\ref{fig:main}a (lower right) shows the held-out score at each budget. The 4+4+3 allocation at 11 actuators scores highest both without gravity and under gravity, 45.0 and 39.9 out of 100, and the score drops at 12 actuators. We therefore adopt 11 actuators (4+4+3).

\subsection{Mechanism}
\label{sec:design-mech}

\handname{} is driven by eleven DYNAMIXEL XM335-T323-T actuators~\cite{xm335} (exploded views in Fig.~\ref{fig:main}a). The four thumb actuators include two base axes for opposition, and the four index actuators drive abduction and three flexion joints; the distal segment of the wide support is driven through a four-bar linkage, and the remaining joints are driven directly. The simulation model used in Sec.~\ref{sec:exp} is exported from this mechanism.

\subsection{From Human Hand Motion to \handname{}}
\label{sec:design-map}

\handname{} corresponds to the human hand finger by finger only at the thumb and index finger; the ulnar fingers together set the pose of the wide support. Our mapping from a data glove follows this division. \textbf{Act.} The index finger and the two distal thumb joints are mapped joint by joint; the two thumb base axes are solved at every frame by a bounded least-squares fit of the robot thumb tip and joint positions to the glove's hand skeleton, with the tip target drawn onto the opposing finger pad near a pinch. \textbf{Hold.} The wide support follows the ulnar fingers as a group: their mean abduction sets the side swing, and their mean metacarpophalangeal and interphalangeal flexion set its two flexion actuators. This form is used in Sec.~\ref{sec:exp}. Our library also provides a surface-fitting form (Hold--Act Surface Fitting): after a one-minute calibration, the thumb and index actuators are solved to match the human pad positions and pinch vector, and points on the support pads are fitted to the palmar surface spanned by the ulnar fingers.

\section{Preliminary Validation}
\label{sec:exp}

We test H2 in simulation: automatic grasping at the same actuator budget, and one supported-dexterity task under teleoperation.

\subsection{Experimental Setup}
\label{sec:exp-setup}

\textbf{Tasks.} We select three tasks from $\T$ (Table~\ref{tab:tasks}): automatic grasping covers stable holding (G1) and fine manipulation (G2), and teleoperation uses one supported-dexterity task (T1).

\begin{table}[t]
  \caption{Simulation tasks and success criteria.}
  \label{tab:tasks}
  \centering
  \footnotesize
  \setlength{\tabcolsep}{3pt}
  \begin{tabularx}{\columnwidth}{@{}p{2.6cm}Y@{}}
    \toprule
    Task & Success criterion \\
    \midrule
    G1 (auto): stable grasp of varied objects & Object held under gravity for the specified time with slip and rotation below thresholds, then under external forces in 12 directions \\
    G2 (auto): pickup of thin and small parts & Thin parts overhanging a shelf edge and small parts on a table are picked up, lifted to the specified height, and held without dropping \\
    T1 (teleop.): hold spray bottle, pull trigger & Bottle lifted off the table and its trigger fully pulled three times within the time limit \\
    \bottomrule
  \end{tabularx}
\end{table}

\textbf{Hands.} We compare \handname{} with three 11-actuator baselines: five fingers with even allocation, five fingers with thumb--index priority, and three digits with a narrow third finger. The two five-finger baselines are obtained from a 20-actuator five-finger hand~\cite{wujihand}, which also serves as a reference, by coupling joints, so they share its geometry. The narrow three-digit baseline is \handname{} with the wide support narrowed to the width of the index finger, so it differs from \handname{} only in support width.

\textbf{Protocol.} All hands run in one simulator with the same contact parameters and success criteria. Automatic grasping uses the same grasp-search budget for every hand--object pair, and the resulting grasps are verified in physics simulation against Table~\ref{tab:tasks}. Teleoperation is performed by one operator wearing a data glove, with the wrist driven by a hand-worn tracker from a fixed start pose, with the same time limit. \handname{} and its narrow variant use the mapping of Sec.~\ref{sec:design-map}; the five-finger hand uses its own retargeting.

\subsection{Automatic Grasping: Same-Budget Comparison}
\label{sec:exp-grasp}

Table~\ref{tab:grasp} reports the results. On fine manipulation (G2), \handname{} is the best of the 11-actuator designs: it picks up all six thin parts with the highest share of successful attempts and three of the four small parts, against at most one for any five-finger hand. With the same allocation, the wide support beats the narrow finger on both holding measures and on the share of successful thin-part pickup attempts, which isolates the benefit of support width. On stable holding (G1), \handname{} holds 25 of 30 objects where the five-finger hands hold all 30; four of its five failures are 100\,mm objects. H2 is thus supported on fine manipulation and on support width, and delimited on large-object holding.

\begin{table}[t]
  \caption{Automatic grasping in simulation: objects held (G1, of 30) and picked up (G2: thin of 6 with the share of successful attempts, small of 4).}
  \label{tab:grasp}
  \centering
  \footnotesize
  \setlength{\tabcolsep}{2.5pt}
  \begin{tabular}{@{}lccccccc@{}}
    \toprule
     & & & \multicolumn{2}{c}{G1} & \multicolumn{3}{c}{G2} \\
    \cmidrule(lr){4-5}\cmidrule(lr){6-8}
    Configuration & Act. & $\rho$ & Hold & Pert. & Thin & Att.\,\% & Small \\
    \midrule
    Five-finger (reference) & 20 & 60\% & 30 & 29 & 6 & 21.7 & 1 \\
    Five-finger, even & 11 & 55\% & 30 & 30 & 6 & 18.9 & 0 \\
    Five-finger, thumb--index & 11 & 27\% & 30 & 30 & 6 & 25.0 & 1 \\
    Three-digit, narrow & 11 & 27\% & 23 & 21 & 6 & 20.6 & \textbf{3} \\
    \handname{} & 11 & 27\% & 25 & 25 & 6 & \textbf{25.5} & \textbf{3} \\
    \bottomrule
  \end{tabular}
\end{table}

\subsection{Teleoperation: Holding a Spray Bottle While Pulling Its Trigger}
\label{sec:exp-teleop}

\begin{figure}[t]
  \centering
  \includegraphics[width=0.8\columnwidth]{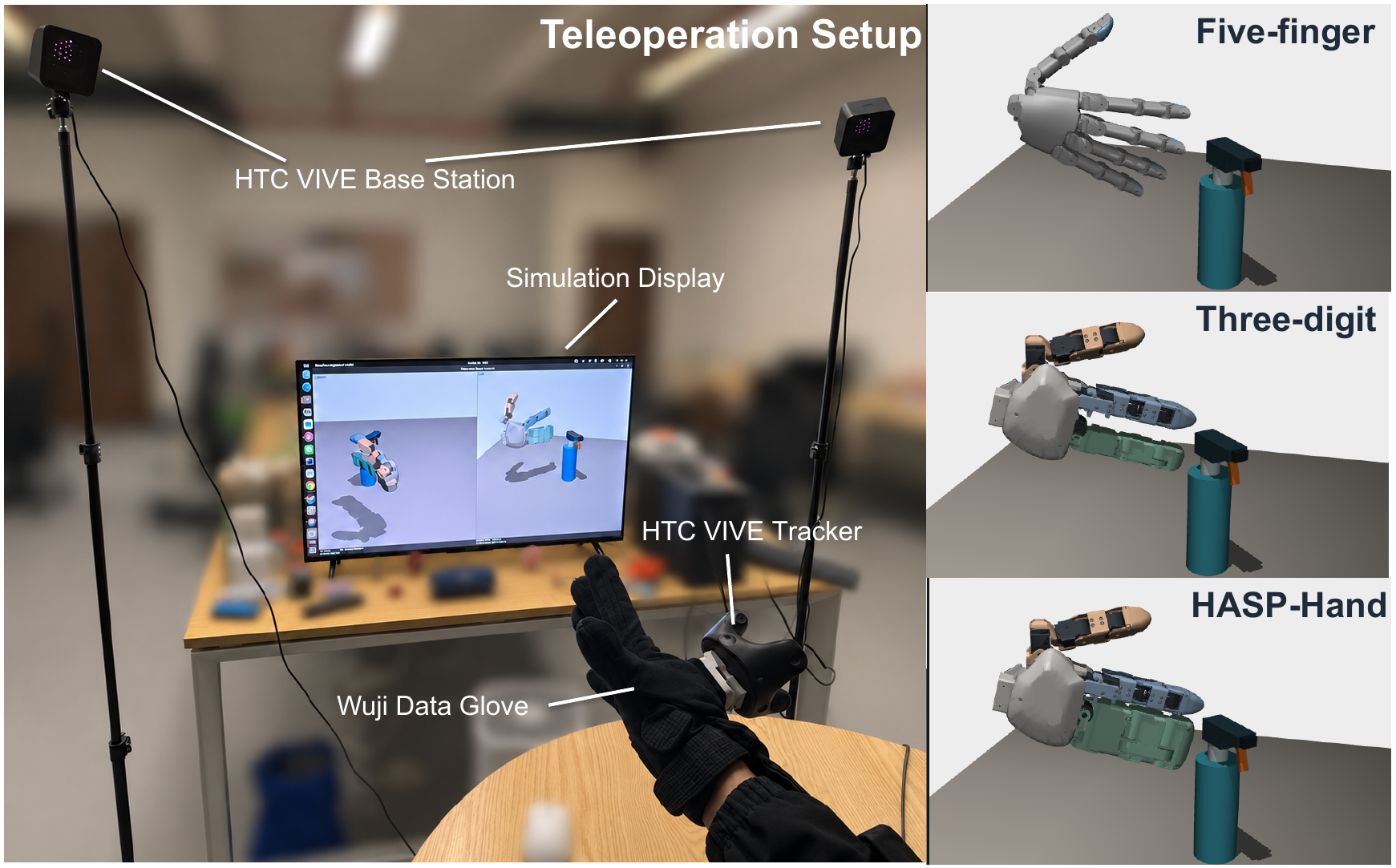}
  \caption{Teleoperation setup (left) and the three hands compared on task T1 (right).}
  \label{fig:teleop}
\end{figure}

In T1 the wide support, palm, and thumb hold the bottle while the index finger pulls the trigger (Fig.~\ref{fig:teleop}). After warm-up attempts with each hand, ten trials are counted (Table~\ref{tab:teleop}); time is measured from lift-off to the third pull, and slip relative to the palm. \handname{} completes 7 of 10 trials, the narrow three-digit hand 3, and the five-finger reference 1, in which the bottle slips by 55\,mm. Both baselines usually lift the bottle and then lose it, often while pulling the trigger; \handname{} does so once. With the same allocation and mapping, widening the support raises the success rate from 30\% to 70\%. Under teleoperation, independently actuated fingers may be harder to coordinate into a stable support surface. Hands were tested in the order \handname{}, five-finger, narrow; the five-finger hand uses its own retargeting, so its row is indicative. Takes aborted before an outcome are repeated.

\begin{table}[t]
  \caption{Teleoperated task T1 in simulation (one operator; ten trials per hand after warm-up). Time and slip are medians over successes.}
  \label{tab:teleop}
  \centering
  \footnotesize
  \setlength{\tabcolsep}{2.5pt}
  \begin{tabular}{@{}lcccc@{}}
    \toprule
    Configuration & Success & Lost after lift & Time (s) & Slip (mm) \\
    \midrule
    Five-finger (reference, 20 act.) & 1/10 & 9/10 & 2.4 & 55.1 \\
    Three-digit, narrow & 3/10 & 6/10 & 2.7 & 6.5 \\
    \handname{} & \textbf{7/10} & \textbf{1/10} & 3.5 & 8.7 \\
    \bottomrule
  \end{tabular}
\end{table}

\section{Limitations and Future Work}
\label{sec:plan}

\textbf{Limitations.} First, supported dexterity is delineated from manually annotated demand levels. Second, \handname{} is designed for $\Tsd$; on tools that require independent middle-finger force and on non-prehensile tasks with many independently moving fingers, we expect it to fall short of five-finger designs. Third, the simulated baselines are used as designed, with grasp primitives and retargeting built per hand, so part of any gap may come from these and not from the allocation. Fourth, the search is confined to the three-module architecture and cannot show that it is optimal.

\subsection{Future Work}

\textbf{H1: functional ablation.} We will lock the joints of the thumb, the index finger, and the wide support one at a time and repeat the evaluation of Table~\ref{tab:tasks}. H1 predicts separable effects: locking the thumb or index finger mainly lowers the success rates of G2 and T1, whereas locking the side swing or flexion of the wide support mainly increases bottle slip in T1 and lowers holding in G1.

\textbf{H2: a more complete same-budget comparison.} Future experiments will extend teleoperation to twisting a bottle cap, in-hand reorientation, and scissor cutting, with more operators and repetitions. H2 is refuted if the even five-finger design is no worse than \handname{} on $\Tsd$; if the narrow three-digit design matches \handname{}, what matters is the allocation and not the width of the support.

\textbf{H3: executability of human demonstrations.} We will apply the offline mapping of Sec.~\ref{sec:design-map} to held-out clips from datasets with object poses (OakInk2, ARCTIC, and HOT3D). Under kinematic replay, we will report fingertip errors and the fraction of executable clips. H3 predicts that non-executable clips concentrate where the middle finger moves independently of the ring and little fingers; if failures are unrelated to this, our explanation of the capability boundary does not hold.

\textbf{Hardware and design analysis.} We will perform the four tasks of Fig.~\ref{fig:main}b on the prototype and compare with a parallel gripper, a commercial three-finger hand, and a high-DoF five-finger hand.

\bibliographystyle{plainnat}
\bibliography{references}

\end{document}